\documentclass[sigconf,balance=false]{acmart}

\setcopyright{none}
\acmConference[Kaggle Competition]{Filament Segmentation Challenge}{2026}{\href{https://www.kaggle.com/competitions/filament-segmentation-2026}{kaggle.com/competitions/filament-segmentation-2026}}
\acmBooktitle{Competition Report}
\acmDOI{}
\acmISBN{}

\usepackage{xcolor}
\newif\ifguideStyle
\guideStyletrue

\usepackage{mathtools}

\usepackage{subcaption}

\usepackage{tabularx}
\usepackage{multirow}

\ifdefined\XeTeXtracingfonts\XeTeXtracingfonts=0\fi
\usepackage{tikz}
\usetikzlibrary{arrows.meta,positioning}
\guideStylefalse

\begin{document}
\title[Native Maps and Detector Evidence for Solar Filaments]{Solar Filament Instance Segmentation with Native Maps and Detector Evidence}
\subtitle{First-Place Solution to the Solar Filament Segmentation Challenge 2026 (IEEE BigData Cup)}
\author{Donato Riccio}
\email{donato.riccio@studenti.unimercatorum.it}
\affiliation{\department{Department of Engineering and Science}\institution{Universitas Mercatorum}\streetaddress{Piazza Mattei 10}\city{Rome}\postcode{00186}\country{Italy}}

\begin{abstract}
We describe the first-place solution to the Solar Filament Segmentation Challenge 2026, an IEEE BigData Cup competition. Solar filament annotations differ in both object presence and boundary extent. Our solution combines two U-Nets that predict the mean annotation mask at native 2048-pixel resolution with two Mask R-CNN models that supply instance evidence. A component tree offers alternative outlines and separations; a learned utility model selects a non-overlapping set. On all 707 training observations, excluding each queried annotation group from neural and utility fitting gives panoptic quality (PQ) 0.458, with a conditional 90\% group-bootstrap interval of 0.446--0.474. Removing both detectors lowers PQ by 0.0096; the best fixed threshold scores 0.399. On 296 multiply annotated observations with identical target weights, mean overlapping-pair IoU is 0.605 for the model and 0.517 between annotators. Misses and fine structures remain limitations. The four-network package contains 546~MB of weights. Its complete CPU notebook reproduces a submission scored 0.41 on the public leaderboard. Code, weights and notebook: \url{https://github.com/0xDonato/solar-filament-segmentation-2026}. These evaluations measure agreement with annotations; physical completeness and magnetic chirality remain unmeasured.
\end{abstract}
\maketitle

\section{Introduction}
This report describes our solution to the Solar Filament Segmentation Challenge~2026 \cite{filament-segmentation-2026}, which the organizing committee awarded first place (team ``adversarial looper''). The challenge, launched on July~10,~2026, is organized by the Earth-Space AI Research (ESAIR) Lab\footnote{\href{https://www.esairlab.com/home}{www.esairlab.com/}}. This challenge utilizes the MAGFiLO dataset for evaluation of the segmentation algorithms \cite{ahmadzadeh2024dataset}.

The practical task is to recover complete, separate filament masks from one GONG H-$\alpha$ image. Thin structures make boundary placement consequential: a few pixels can change whether a predicted filament matches an annotation. Experts also differ on which faint structures to include and whether nearby pieces belong together. MAGFiLO preserves independent annotations, allowing these sources of disagreement to be examined directly~\cite{ahmadzadeh2024dataset}.

Our system separates pixel evidence from the decision about which instances to return. Two native-resolution maps supply candidate outlines. Two detectors provide complementary evidence about object presence. A learned decision layer then chooses among whole components and their parts. The public filseg notebook~\cite{tushhaaarrrr2026filseg} supplies the component-tree, hurdle-utility and dynamic-programming approach. We evaluate a compact four-network implementation with complete annotation-group exclusions, native-mask component tests and the organizers' overlap and continuity measures. A second annotator provides a consistency reference whose limitations are explicit.

\section{Method}
\subsection{Data and evaluation target}
The supplied training data contain 707 grayscale JPEGs at $2048\times2048$ pixels, from six GONG stations over 2011--2022. There are 1,154 annotation records and 8,199 filament polygons. Of the observations, 411 have one record, 145 have two and 151 have three. Each observation's records belong to one annotation group. Nineteen groups occur in training; the MAGFiLO annotation project formed 24 groups of three annotators~\cite{ahmadzadeh2024dataset}. The fraction of test observations assigned to unseen groups is unknown. The supplied test set contains 180 images without available labels.

We follow the organizers' self-evaluation code. For each observation, every predicted instance is compared with every filament in each annotation record. A pair matches at intersection over union (IoU) strictly above 0.5. True positives (TP) are these matched pairs; unmatched predictions and reference filaments are false positives (FP) and false negatives (FN), respectively. Pooling these counts and matched IoUs over all records gives panoptic quality~\cite{kirillov2019panoptic}:
\begin{equation}
\mathrm{PQ}=\frac{\sum_{\mathrm{matched\ pairs}}\mathrm{IoU}}
{\mathrm{TP}+\frac12\mathrm{FP}+\frac12\mathrm{FN}}.
\end{equation}
Reference polygons can overlap, so evaluation uses the complete native pair matrices. The host confirms the PQ protocol and leaves additional test-evaluation details undisclosed~\cite{host2026ruling753665,host2026ruling753816}. Our local results therefore characterize the supplied annotations and evaluation code.

\subsection{Image evidence}
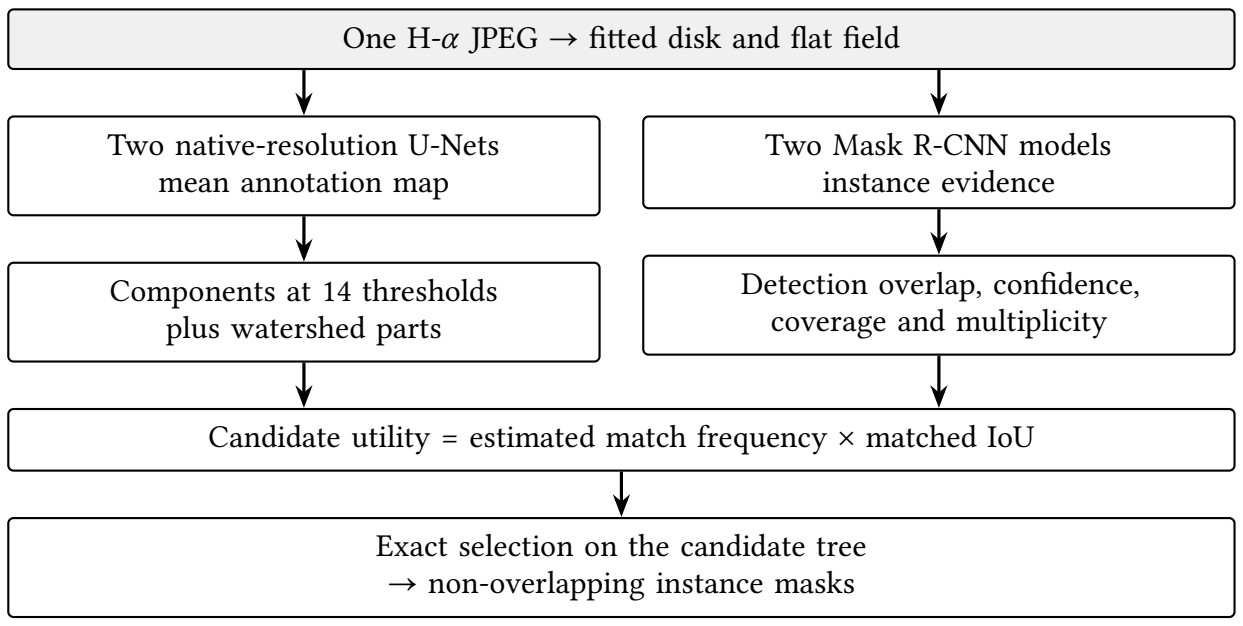
\begin{figure}[t]
\centering
\begin{tikzpicture}[
font=\scriptsize, >={Stealth[length=1.5mm]},
box/.style={draw,rounded corners=1pt,align=center,inner sep=3pt,text width=37mm},
wide/.style={box,text width=79mm}, arr/.style={->,semithick}]
\node[wide,fill=gray!12] (input) {One H-$\alpha$ JPEG $\rightarrow$ fitted disk and flat field};
\node[box,below=3mm of input.south west,anchor=north west] (maps) {Two native-resolution U-Nets\\mean annotation map};
\node[box,below=3mm of input.south east,anchor=north east] (det) {Two Mask R-CNN models\\instance evidence};
\node[box,below=3mm of maps] (tree) {Components at 14 thresholds\\plus watershed parts};
\node[box,below=3mm of det] (evidence) {Detection overlap, confidence,\\coverage and multiplicity};
\node[wide,below=3mm of tree.south west,anchor=north west] (utility) {Candidate utility = estimated match frequency $\times$ matched IoU};
\node[wide,below=3mm of utility] (output) {Exact selection on the candidate tree\\$\rightarrow$ non-overlapping instance masks};
\draw[arr] (input.south -| maps.north) -- (maps.north);
\draw[arr] (input.south -| det.north) -- (det.north);
\draw[arr] (maps) -- (tree);
\draw[arr] (det) -- (evidence);
\draw[arr] (tree.south) -- (tree.south |- utility.north);
\draw[arr] (evidence.south) -- (evidence.south |- utility.north);
\draw[arr] (utility) -- (output);
\end{tikzpicture}
\caption{The four-network system. Dense maps define possible outlines; detector outputs help decide which candidates to retain. All inference inputs come from the supplied image.}
\Description{A flat-fielded image feeds two U-Nets and two Mask R-CNN models. The U-Net mean creates a component tree. Detector evidence and image descriptors supply candidate utilities, followed by exact selection of disjoint masks.}
\label{fig:flow}
\end{figure}

Figure~\ref{fig:flow} shows how the four networks contribute to one segmentation. Preprocessing fits the solar limb with 360 radial profiles and a trimmed circle fit. A per-image median centre-to-limb profile and a smooth background normalize the image:
\begin{equation}
F(x)=\frac{I(x)}{\max\{I_{\mathrm{clv}}(x)B(x),1\}}.
\end{equation}
The profile uses 200 annuli; the background uses a Gaussian scale of 90 native pixels with two passes of robust outlier masking. Pixels outside $0.985$ fitted solar radii are neutral. The flat field is stored on $[0.5,1.5]$ in eight bits. This image-only normalization reduces slowly varying illumination before the networks assess filament contrast.

Two U-Nets~\cite{ronneberger2015unet} use EfficientNetV2-S encoders~\cite{tan2021efficientnetv2}, initialized from ImageNet-pretrained weights. Each has one input channel, $5(F-1)$, and one output map. Targets are the per-pixel mean of the observation's record masks. They retain intermediate values where annotators disagree. Training uses binary cross-entropy plus half a soft Dice loss, crops of $1024\times1024$ native pixels and batch size eight. Half the crop centres are sampled near annotated foreground. AdamW uses learning rate $5\times10^{-4}$, weight decay $10^{-4}$, 250 warm-up updates and cosine decay to 1\% of the initial rate. Gradients are clipped at one; inference uses the exponential moving average with decay 0.999.

The first network trains for 12,000 updates. The second trains for 24,000 updates, with a different seed, additional random rotations and zoom up to $1.4\times$. Its targets move 0.24 pixels down during training and its predicted map moves back up before averaging. This shift follows the small vertical annotation-to-image offset measured by cross-correlation. Both use dihedral augmentation, contrast changes, small offsets, blur and noise. At inference, each reads the complete native frame under four flips; the eight restored probability maps are averaged equally and rounded once to eight bits. Cropping is a training procedure; inference retains the full image context.

Two Mask R-CNN models~\cite{he2017maskrcnn} use TorchVision's ResNet-50-FPN v2 implementation and generic COCO weights~\cite{torchvision2026maskrcnnv2}. They read the flat field at 1024 pixels, with three identical channels, and use a $56\times56$ mask head. One samples a single annotator's complete record per image. The other clusters corresponding filaments across records at IoU above 0.5 and samples one representative outline per cluster, including objects drawn by only one annotator. This supplies two forms of instance evidence without treating overlapping copies as separate training objects. Detector training uses 24 epochs, batch size four, dihedral augmentation and AdamW at $2\times10^{-4}$ with 200 warm-up updates and cosine decay. Detections retain scores of at least 0.05, non-maximum suppression at 0.7 and at most 100 instances per model.

\subsection{Candidate masks and selection}
A single threshold forces all filaments to use the same probability level. We retain alternatives at 14 levels: 0.05--0.60 in steps of 0.05, followed by 0.70 and 0.80. Hole filling and eight-connected components produce nested masks; components smaller than 20 native pixels are excluded. When a component separates into several components at the next level, a watershed of the negative probability map adds candidate parts with fuller extents. Containment defines a forest of alternatives. Selecting a node excludes its ancestors and descendants, giving pixel-disjoint instances.

Each candidate has 41 descriptors of tree position, map values, image contrast, shape, position on the fitted disk, crowding and image context. Each detector adds six descriptors: best mask IoU, its confidence, best confidence-weighted IoU, covered share, the number of overlaps above IoU 0.3, and mask-confidence-weighted IoU. A hurdle model estimates $\hat u=\hat h\hat m$: $\hat h$ predicts the fraction of records with a strict match, and $\hat m$ predicts the mean best matched IoU conditional on a match. Candidates are weighted by their observation's record count. Both gradient-boosted models use 400 iterations, learning rate 0.05, seven leaves, minimum leaf size 40 and L2 penalty one.

For a fixed penalty $\tau$, a bottom-up pass chooses a node, its descendants or no instance. With children $\mathrm{ch}(v)$ of node $v$, its best value is
\begin{equation}
V(v)=\max\left\{0,\hat u(v)-\tau,\sum_{w\in\mathrm{ch}(v)}V(w)\right\}.
\end{equation}
This maximizes the learned additive objective exactly over the available tree. Utility errors, missing candidates and reference overlaps limit its connection to host PQ. We retain operating points $\tau=0.26$ and 0.30; the packaged default is 0.30. Selected masks are exported directly as COCO run-length encodings, with no pixel overlap, as the host requires~\cite{host2026ruling753816}.

\section{Validation and results}
\subsection{Group exclusions and uncertainty}
Local evaluation covers all 707 observations with neural models trained outside four blocks of annotation groups. For each queried group, the utility models are fitted on other groups within that same neural held-out block. Thus the neural models have seen no calibration or query observation from the block, and utility fitting excludes the queried group. Nineteen utility pairs supply one prediction per observation. All component comparisons share these roles, maps, targets and settings. Every score is recomputed from the resulting native masks.

We report 90\% percentile intervals from 2,000 bootstrap draws over whole annotation groups, paired for differences. These intervals condition on the fitted networks, selected recipes and observed groups. Groups share four neural model sets, each containing four networks (16 neural fits in total). The intervals omit retraining variability, configuration search and unknown test annotation styles. Group exclusion also leaves temporal proximity between observations possible; it does not establish generalization to independent future observing periods.

\subsection{Which components contribute?}
At $\tau=0.30$, PQ is 0.4576 (group interval 0.4462--0.4737). Table~\ref{tab:components} measures component removals under this same protocol. Removing both detector feature sets costs 0.0096 PQ. The record-trained detector contributes a further 0.0025 beside the across-record detector. The latter's additional 0.0020 at this operating point has an interval crossing zero. Both detectors are retained, while the uncertainty on their individual increments remains visible.

The best fixed-threshold connected-components result is 0.3990, at threshold 0.55. It uses the same map, hole filling and minimum area as the candidate generator. Its threshold is chosen on these evaluation observations from all 14 levels, favoring this comparator; it is not an independently tuned test. The full candidate-and-utility system exceeds it by 0.0586 PQ. The difference measures the joint contribution of the candidate tree and learned utility.

\begin{table}[t]
\centering
\footnotesize
\setlength{\tabcolsep}{3pt}
\caption{Native PQ on all 707 observations. Changes are relative to the full system at $\tau=0.30$; brackets give paired 90\% group-bootstrap intervals. Utility models are refitted for each detector removal.}
\label{tab:components}
\begin{tabularx}{\columnwidth}{@{}Xr r@{}}
\toprule
System & PQ & $\Delta$PQ [90\% interval] \\
\midrule
Full & 0.4576 & --- \\
Without record detector & 0.4550 & $-$.0025 [$-$.0048, $-$.0005] \\
Without across-record detector & 0.4556 & $-$.0020 [$-$.0048, +.0001] \\
Without both detectors & 0.4479 & $-$.0096 [$-$.0131, $-$.0064] \\
Fixed threshold/components & 0.3990 & $-$.0586 [$-$.0650, $-$.0508] \\
\bottomrule
\end{tabularx}
\end{table}

Changing the penalty from 0.30 to 0.26 gives PQ 0.4577, a difference of 0.0002 with group interval $-0.0018$ to $+0.0026$. The local evaluation does not resolve their ordering. The complete CPU deployment at 0.30 has a public leaderboard score of 0.41. Our final selection adds an optional outline step after selection: each selected filament regrows thin side branches (barbs) where its map exceeds 0.3 within 8 pixels, which adds 0.32\% of mask area and also scores 0.41. Its dense networks are refitted on all training observations; one fixed model from each detector family and one utility pair fitted on the out-of-fold bank complete inference. Those deployment masks differ from the group-held-out masks used for local evaluation. The local score and its interval therefore do not predict a private leaderboard score directly.

\subsection{Comparison with annotation consistency}
The 296 observations with multiple annotations allow a second annotator to act as a comparator. We evaluate every ordered pair of distinct records, giving 1,196 comparisons across 12 groups. For identical target weights, each model-to-record comparison is repeated $R-1$ times when the observation has $R$ records. Both arms then face the same 1,196 target-record weights. Repetition adds no independent observation; bootstrap resampling keeps comparisons from one group together.

\begin{figure*}[t]
\centering
\includegraphics[width=\textwidth]{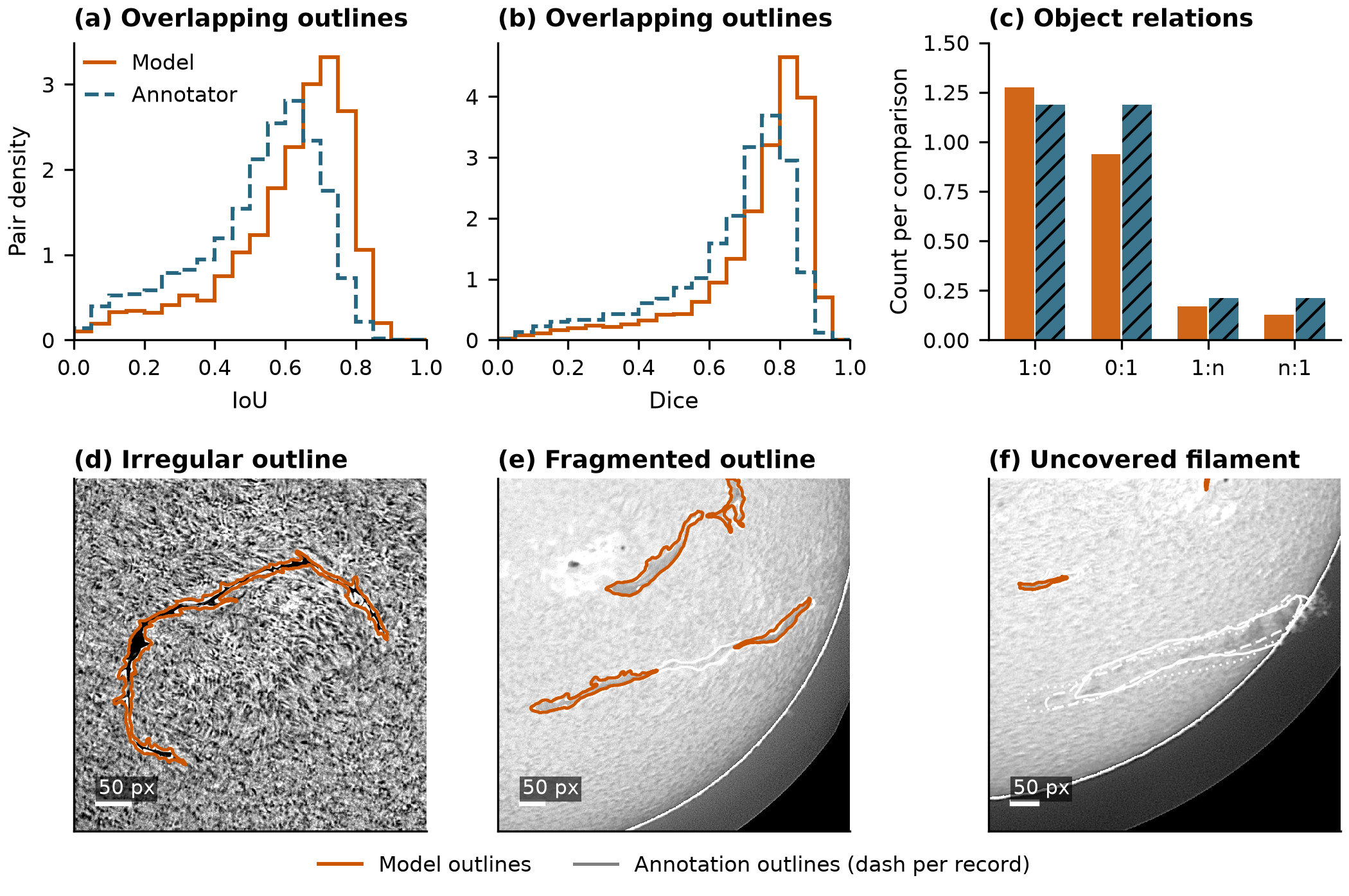}
\caption{Annotation consistency and native held-group examples. (a,b) IoU and Dice distributions over overlapping pairs on 296 observations, with identical target-record weights in both arms. (c) Relations per comparison: 1:0, uncovered reference; 0:1, uncovered prediction; 1:n, split; n:1, merge ($n\ge2$). Orange: model at $\tau=0.30$; blue: second annotator. Examples from all 707 observations: (d) least convex matched polygon with at least median annotated area; (e) most fragmented reference in the observation with the highest split rate; (f) largest completely uncovered polygon that has a corresponding filament in all three records (cross-record IoU above 0.2). White outlines use one dash pattern per record; orange outlines are predictions. Crops use a linear 2nd--98th percentile display stretch; bars are 50 native pixels. These selected examples illustrate geometry and failures; they do not estimate prevalence.}
\Description{IoU and Dice histograms compare model outlines with second-annotator outlines. A bar chart gives uncovered-object, split and merge counts. Three raw-image crops overlay annotation and prediction outlines, showing an irregular matched object, fragmented predictions and an uncovered reference filament.}
\label{fig:committee}
\end{figure*}

Table~\ref{tab:agreement} and Fig.~\ref{fig:committee} show the organizers' measures. Mean IoU over all overlapping pairs is 0.605 for predictions and 0.517 between annotators; the paired difference is 0.0879 (group interval 0.0674--0.1010). The analogous Dice means are 0.736 and 0.661. These pair means exclude non-overlapping objects, which remain visible through the uncovered-object counts and PQ.

Splits count reference filaments touched by at least two predictions; merges count predictions touching at least two reference filaments. They occur less often for the model in this comparison. Uncovered reference filaments occur 1.276 times per comparison for the model and 1.187 for a second annotator; the paired group interval for their difference spans $-0.256$ to $+0.468$. The corresponding uncovered-prediction difference also remains unresolved. A lower split count alone can coexist with missing structures, so continuity and detection must be assessed together.

\begin{table}[t]
\centering
\footnotesize
\caption{Identically weighted consistency comparison on 296 observations: 1,196 target-record comparisons per arm. The model uses $\tau=0.30$. Relations use any positive overlap; these uncovered-object counts differ from PQ's IoU-$0.5$ misses.}
\label{tab:agreement}
\begin{tabularx}{\columnwidth}{@{}Xrr@{}}
\toprule
Measure & Model & Second annotator \\
\midrule
PQ & 0.455 & 0.340 \\
Mean IoU, overlapping pairs & 0.605 & 0.517 \\
Mean Dice, overlapping pairs & 0.736 & 0.661 \\
Uncovered references/comparison & 1.276 & 1.187 \\
Uncovered predictions/comparison & 0.937 & 1.187 \\
Splits/comparison & 0.171 & 0.212 \\
Merges/comparison & 0.128 & 0.212 \\
\bottomrule
\end{tabularx}
\end{table}

\section{Interpretation and limitations}
The candidate hierarchy allows adjacent filaments to take different extents and to separate where the map supports a split. Detector evidence improves the decision layer even though the detectors operate at half resolution. The matched comparison shows closer agreement with supplied outlines on average, alongside fewer geometric splits and merges. Independent human annotations remain a description of consistency: averaging annotation tendencies can outperform one annotator against another without establishing physical completeness.

The missed object and fragmentation examples in Fig.~\ref{fig:committee} expose remaining recognition and continuity errors. Faint filaments, uncertain connections and small side branches can contribute little pixel area while being scientifically important. Our overlap and relation measures do not quantify barb fidelity or magnetic chirality. A dedicated assessment of those structures is needed before using the masks for such physical inferences. Annotation-group holdouts strengthen the exclusion boundary, while temporal dependence and repeated recipe selection still constrain generalization claims.

A separate exploratory check of skeleton branches at least eight pixels long at $\tau=0.26$ gives point gains in annotation-chirality accuracy beyond latitude of 4.4 percentage points for predicted masks and 11.4 for human outlines. A logistic reader leaves one annotation group out, using 1,935 and 2,720 detected-reference readings from 269 observations. Those masks use nonnested neural and utility folds, and the two reading cohorts have different weights. The difference therefore does not isolate barb quality; this check reinforces the need for targeted fine-structure evaluation.

The public score is below local PQ. This study does not separate contributions from deployment fits, sampling and undisclosed test details. Actual leaderboard evidence and the committee's broader criteria remain necessary for evaluating an entry. The system supplies a reproducible reference for changes in whole-object recognition and thin-branch retention; each extension needs a complete held-out comparison.

\section{Reproducibility}
The accompanying MIT-licensed package contains source, configurations, a demonstration notebook and 546~MB in six tensor shards, one utility-array file and one inference manifest; the largest file is 94.5~MB. Network tensors use safetensors and the utility models use primitive arrays. Training uses official competition images and labels with generic ImageNet and COCO initialization. Inference reads only one supplied JPEG, without observation metadata, neighbouring frames or external annotations, following the allowed-input ruling~\cite{host2026ruling753665}.

The complete default notebook processes all 180 test images and executes all four code cells. A CPU-only run on an Apple M-series Mac takes 3.70~h and reproduces the 1,152-mask CSV scored 0.41 byte for byte. A complete RTX PRO 6000 Blackwell Max-Q run takes 119.15~s, including loading and its final figure; its 1,119-mask output is unscored. These are completion measurements under different environments. Floating-point differences can change masks near thresholds, so cross-device score equivalence is unmeasured. The package documents the backend and output comparison needed for a reproducible evaluation.

\section{Acknowledgment}\label{sec:acknowledgment}
The organization of the Filament Segmentation Challenge 2026 is partially supported by the U.S. National Science Foundation (NSF) under Grant No. 2209912 and 2433781, directorate for Computer and Information Science and Engineering (CSE), and Office of Advanced Cyberinfrastructure (OAC), and Grant No. 2511630, AST Division Of Astronomical Sciences and MPS Directorate for Mathematical and Physical Sciences.

The Filament Segmentation Challenge 2026 is sponsored by the U.S. National Science Foundation (NSF) National Solar Observatory (NSO).

This work utilizes GONG data obtained by the NSO Integrated Synoptic Program, managed by the National Solar Observatory, which is operated by the Association of Universities for Research in Astronomy (AURA), Inc. under a cooperative agreement with the National Science Foundation and with contribution from the National Oceanic and Atmospheric Administration. The GONG network of instruments is hosted by the Big Bear Solar Observatory, High Altitude Observatory, Learmonth Solar Observatory, Udaipur Solar Observatory, Instituto de Astrofísica de Canarias, and Cerro Tololo Interamerican Observatory.

\bibliographystyle{ACM-Reference-Format}
\bibliography{main_compact}
\end{document}